\documentclass[pdflatex,sn-nature]{sn-jnl}

\setcitestyle{super,open={},close={},sort&compress}

\usepackage{graphicx}%
\usepackage{multirow}%
\usepackage{amsmath,amssymb,amsfonts}%
\usepackage{amsthm}%
\usepackage{mathrsfs}%
\usepackage[title]{appendix}%
\usepackage{xcolor}%
\usepackage{textcomp}%
\usepackage{manyfoot}%
\usepackage{booktabs}%
\usepackage{algorithm}%
\usepackage{algorithmicx}%
\usepackage{algpseudocode}%
\usepackage{listings}%
\usepackage{natbib}
\usepackage{tabularx}
\usepackage{array}
\usepackage[table]{xcolor}
\usepackage{enumitem}   
\usepackage{makecell}
\usepackage[T5,T1]{fontenc}
\definecolor{greenbg}{RGB}{198,239,206} 
\newcolumntype{C}[1]{>{\centering\arraybackslash}p{#1}}

\theoremstyle{thmstyleone}%
\theoremstyle{thmstyletwo}%
\theoremstyle{thmstylethree}%

\begin{document}
\title[Article Title]{Neurai-VN -- A multimodal digital phenotyping dataset for depression and anxiety under free-living conditions
}
\author[1,2]{\fnm{Cuong Q.} \sur{Pham}}
\author[1,2]{\fnm{Duong T. H.} \sur{Vu}}
\author[2]{\fnm{Long K. H.} \sur{Nguyen}}
\equalcont{These authors contributed equally to this work.}
\author[5]{\fnm{Hung K.} \sur{Nguyen}}
\equalcont{These authors contributed equally to this work.}
\author[3,4]{\fnm{Thu M. N.} \sur{Phan}}
\equalcont{These authors contributed equally to this work.}
\author[6]{\fnm{Dung T. T.} \sur{Duong}}
\author[5]{\fnm{Duy T. H.} \sur{Le}}
\author[7]{\fnm{Nicolas} \sur{Vuillerme}}
\author*[3,4]{\fnm{Huong T. T.} \sur{Ha}}
\email{htthuong@hcmiu.edu.vn}
\author*[1,2]{\fnm{Hieu H.} \sur{Pham}}
\email{hieu.ph@vinuni.edu.vn}

\affil[1]{\orgdiv{College of Engineering and Computer Science}, \orgname{VinUniversity}, \orgaddress{\city{Hanoi}, \country{Vietnam}}}
\affil[2]{\orgdiv{VinUni-Illinois Smart Health Center}, \orgname{VinUniversity}, \orgaddress{\city{Hanoi}, \country{Vietnam}}}


\affil[3]{\orgdiv{School of Biomedical Engineering}, \orgname{International University}, \orgaddress{\city{Ho Chi Minh City}, \country{Vietnam}}}

\affil[4]{\orgname{Viet Nam National University Ho Chi Minh City}, \orgaddress{\city{Ho Chi Minh City}, \country{Vietnam}}}

\affil[5]{\orgdiv{School of Science, Engineering and Technology}, \orgname{RMIT University Vietnam}, \orgaddress{\city{Ho Chi Minh City}, \country{Vietnam}}}

\affil[6]{\orgdiv{Neurology Department}, \orgname{Nguyen Tri Phuong Hospital}, \orgaddress{\city{Ho Chi Minh City}, \country{Vietnam}}}

\affil[7]{University Grenoble Alpes, CNRS, Grenoble INP, LIG Sangria, Grenoble, France}

\newpage
\abstract{ 
Despite affecting hundreds of millions of people globally, depression and anxiety remain understudied through digital phenotyping in resource-constrained settings, where limited clinical capacity highlights the need for scalable monitoring. In this work, we present Neurai-VN, a multimodal dataset from a Vietnamese population integrating passive sensing and active assessments across multiple temporal scales. Data were collected from 100 Vietnamese adults recruited from the general population over two weeks. Participants were grouped into four mutually exclusive diagnostic groups based on clinical assessments: depressive disorders, anxiety disorders, healthy controls, and other psychiatric conditions. The dataset contains (1) wearable signals and smartphone-derived data captured under free-living conditions; (2) clinical assessment data, including DSM-5-based psychiatric diagnoses and symptom severity ratings; and (3) repeated self-reports, including PHQ-9, GAD-7, daily symptom reports, and mood logs. Overall, the released dataset contains 1,730 participant-day records from 13 passive sensing modalities and 3,581 self-report records. The Neurai-VN dataset provides a resource for reproducible computational analyses and machine learning research on multimodal digital phenotyping for mental health-related outcomes.
}
\maketitle
\newpage
\section*{Background \& Summary}
\label{sec:background_summary}
Mental health disorders represent one of the most significant and underestimated public health challenges of the present era:
over one billion people worldwide currently live with a diagnosable condition, with anxiety and depression ranking as the second leading cause of long-term disability and costing the global economy an estimated US\$1 trillion annually in lost productivity 
\cite{WHO2025, WHO2025Atlas}. 
This burden shows no sign of abating: anxiety and depressive disorders together accounted for 63.1\% of all mental health disorder cases in 2021, 
and forecasts based on the Global Burden of Disease Study (GBD) 2021 cases to surpass 515 million for anxiety and 466 million for depressive disorders by 2040 \cite{zhang2025global}, with low- and middle-income countries (LMICs) driving the majority of this growth \cite{chen2025dynamic}.
Across LMICs, the treatment gap is most acute: in many settings, between 76\% and 85\% of people with a mental disorder receive no care whatsoever \cite{okesanya2026transforming}, 
and this disparity is structurally reproduced across Southeast Asia, where mental disorders now rank among the top ten causes of disease burden in all countries of the region \cite{szucs2025epidemiology}.       
This crisis is compounded by a severe data deficit: a 2025 retrospective analysis found that more than 80\% of countries worldwide lack recent, 
nationally representative prevalence data on mental health conditions, with low-income and Western Pacific regions facing the greatest gaps \cite{casella2025data}.
 
Digital phenotyping, identified as the moment-by-moment quantification of the individual-level human phenotype \textit{in-situ} using data from personal digital devices \cite{torous2016new}, has emerged as a scalable alternative to conventional clinical assessment \cite{onnela2016harnessing}, offering continuous, passive monitoring of behavioural and physiological signals from smartphones and wearable devices that closely linked to mental health, including mobility, sleep, social communication, screen interaction \cite{oudin2023digital, shen2025passive}.
This approach is particularly timely in resource-constrained settings, where rapid smartphone adoption is creating an growing substrate for population-scale passive sensing: 
mobile broadband penetration across Southeast Asia now regularly exceeds 80 per 100 people \cite{itu2024}, highlighting the potential reach of smartphone-based sensing among populations that remain severely underserved by traditional mental health infrastructure \cite{bufano2023digital}. Wearable devices can provide complementary physiological measures relevant to mental health, for example, those associated with psychiatric relapse \cite{insel2018digital}.
However, mental health data from these populations still relies largely on cross-sectional self-report questionnaires and brief screening instruments collected through clinical or population-based surveys \cite{casella2025data, WHO2025Atlas}: 
data modalities that capture a single moment in time, are susceptible to recall bias and social desirability effects, and are structurally incapable of revealing the temporal dynamics and within-person behavioural fluctuations 
that are central to understanding, predicting, and monitoring mental health states \cite{choi2024digital}.

A recent scoping review of 42 passive sensing studies for mental health monitoring identified several limitations, including small sample sizes (76\%, <100 participants), short monitoring period (45\%, <7 days), and scarce external validation (2\%) \cite{shen2025passive}.
Complementary scoping reviews have examined different aspects of digital phenotyping for mental health. Abd-Alrazaq et al.~\cite{abdalrazaq2023wearable} reviewed 69 studies on wearable AI for anxiety and depression.
Tlachac et al.~\cite{tlachac2025datasets} identified 80 smartphone datasets for depression assessment, while a separate review identified 80 wearable datasets \cite{tlachac2026wearable}.
Among the 80 smartphone datasets, only 22.5\% also included wearable data, while 31.25\% recruited from student populations \cite{tlachac2025datasets}.
These findings highlight the value of integrating multiple sensing modalities and expanding the range of populations represented in digital phenotyping research.
Drawing on these scoping reviews and relevant dataset publications, Tables~\ref{tab:datasets} and~\ref{tab:clinical_datasets} compare selected
longitudinal digital phenotyping studies involving passive sensing and mental health-related assessments.The comparison distinguishes non-clinically
stratified cohorts from clinically characterized or treatment-seeking cohorts, highlighting differences in sensing modalities, monitoring duration, participant populations, assessment instruments, clinical characterization, and data availability.

In this work, we present Neurai-VN\cite{cuong_q_pham_2026_24961549}, a multimodal digital phenotyping dataset for mental health research, collected under free-living, resource-constrained settings. 
Key characteristics of the dataset include the followings:
\begin{itemize}
    \item A clinically characterized cohort of 100 Vietnamese adults, with participants clinically assessed according to DSM-5 criteria and categorized into four groups: depressive disorders (\textit{Dep}; $n=43$), anxiety disorders (\textit{Anx}; $n=18$), healthy controls (\textit{HC}; $n=31$), and other psychiatric conditions (\textit{OPC}; $n=8$).

    \item A real-world, multimodal dataset collected over 2-week via an in-house mobile application installed on participants’ smartphones. Data comprises of 1,730 day-level records across 13 passive sensing modalities with multiple temporal scales, including continuous, event-based, minute-level, and daily measurements.

    \item 3,581 longitudinal self-report records, including 359 weekly PHQ-9 and 347 weekly GAD-7 assessments, 1,344 daily symptom reports, and 1,531 mood logs.
\end{itemize}

The Neurai-VN dataset\cite{cuong_q_pham_2026_24961549} expands the available data resources for digital phenotyping based mental health study by combining psychiatrist-assigned diagnostic group labels with wearable, smartphone, and repeated survey data collected in everyday settings from a cohort of adults recruited from the general population in Vietnam. 
These data can be used to examine associations between clinical diagnoses, self-reported symptoms, and behavioral and physiological measures, develop and evaluate computational methods for multimodal digital phenotyping modeling, and assess the transferability of models developed using data from other populations.

\begin{sidewaystable}[p]
\centering
\scriptsize
\setlength{\tabcolsep}{3pt}
\renewcommand{\arraystretch}{1.25}

\caption{%
Selected longitudinal digital phenotyping studies
involving passive sensing and mental health-related
assessments in non-clinically stratified cohorts.
}
\label{tab:datasets}

\begin{tabularx}{\textwidth}{%
    @{}
    >{\raggedright\arraybackslash}p{3cm}
    >{\centering\arraybackslash}p{0.65cm}
    >{\centering\arraybackslash}p{0.85cm}
    >{\raggedright\arraybackslash}p{2.5cm}
    >{\raggedright\arraybackslash}p{3.5cm}
    >{\raggedright\arraybackslash}p{5cm}
    >{\centering\arraybackslash}p{1cm}
    @{}
}

\toprule

\textbf{Study} &
\textbf{N} &
\textbf{Dur.} &
\textbf{Population} &
\textbf{Assessments} &
\textbf{Clinical characterization} &
\textbf{Access} \\

\midrule

StudentLife\cite{wang2014studentlife}
\newline (2014)
\newline \textit{P, S} &
48 &
10w &
College students (US) &
EMA; PHQ-9; PSS; UCLA-LS &
No predefined clinical groups &
O\cite{data_studentlife} \\[4pt]

TILES-2018\cite{mundnich2020tiles}
\newline (2020)
\newline \textit{W, P, A, S} &
212 &
10w &
Hospital employees (US) &
EMA; PANAS; PSQI &
Occupational cohort &
R\cite{data_tiles2018} \\[4pt]

Chikersal \textit{et al.}
\cite{chikersal2021detecting}
\newline (2021)
\newline \textit{W, P, S} &
138 &
16w &
College students (US) &
BDI-II &
Depressive symptom assessment &
n.r. \\[4pt]

LifeSnaps\cite{yfantidou2022lifesnaps}
\newline (2022)
\newline \textit{W, S} &
71 &
8w &
Adults (GR, IT, SE) &
IPIP; BREQ-2; PANAS; STAI-S; TTM &
No predefined clinical groups &
O\cite{data_lifesnaps} \\[4pt]

TILES-2019\cite{yau2022tiles}
\newline (2022)
\newline \textit{W, P, A, S} &
57 &
3w &
Medical residents (US) &
PSS; OBI; PANAS; PHQ-9; STAI-T &
Occupational cohort &
R\cite{data_tiles2019} \\[4pt]

Baigutanova \textit{et al.}
\cite{baigutanova2025continuous}
\newline (2025)
\newline \textit{W, S} &
49 &
4w &
Office workers and students (KR) &
PHQ-9; GAD-7; ISI; sleep diaries &
Symptom assessment &
O\cite{data_baigutanova} \\

\bottomrule
\end{tabularx}

\vspace{5pt}

\begin{minipage}{\textwidth}
\raggedright
\scriptsize

\textbf{Notes:}
N\,=\,reported cohort size;
Dur.\,=\,per-participant monitoring period;
w\,=\,weeks.
Modalities are indicated below each study name:
W\,=\,wearable sensing;
P\,=\,smartphone sensing;
A\,=\,ambient sensing;
S\,=\,active self-report.
O\,=\,open access;
R\,=\,restricted or controlled access;
n.r.\,=\,not reported.

\smallskip
\textbf{Assessments:}
Selected instruments are listed.
EMA\,=\,Ecological Momentary Assessment;
PHQ-9\,=\,Patient Health Questionnaire-9;
GAD-7\,=\,Generalized Anxiety Disorder-7;
PSS\,=\,Perceived Stress Scale;
UCLA-LS\,=\,UCLA Loneliness Scale;
PANAS\,=\,Positive and Negative Affect Schedule;
PSQI\,=\,Pittsburgh Sleep Quality Index;
BDI-II\,=\,Beck Depression Inventory-II;
IPIP\,=\,International Personality Item Pool;
BREQ-2\,=\,Behavioral Regulation in Exercise Questionnaire-2;
STAI-S/T\,=\,State-Trait Anxiety Inventory
(state/trait subscale);
TTM\,=\,Transtheoretical Model;
OBI\,=\,Oldenburg Burnout Inventory;
ISI\,=\,Insomnia Severity Index.

\smallskip
\textbf{Countries:}
US\,=\,United States;
GR\,=\,Greece;
IT\,=\,Italy;
SE\,=\,Sweden;
KR\,=\,South Korea.

\end{minipage}
\end{sidewaystable}

\begin{sidewaystable}[p]
\centering
\scriptsize
\setlength{\tabcolsep}{3pt}
\renewcommand{\arraystretch}{1.25}

\caption{%
Selected longitudinal digital phenotyping studies
involving passive sensing and mental health-related
assessments in clinically characterized or
treatment-seeking cohorts.
}
\label{tab:clinical_datasets}

\begin{tabularx}{\textwidth}{%
    @{}
    >{\raggedright\arraybackslash}p{3cm}
    >{\centering\arraybackslash}p{0.65cm}
    >{\centering\arraybackslash}p{0.85cm}
    >{\raggedright\arraybackslash}p{2.5cm}
    >{\raggedright\arraybackslash}p{3.5cm}
    >{\raggedright\arraybackslash}p{5cm}
    >{\centering\arraybackslash}p{1cm}
    @{}
}

\toprule

\textbf{Study} &
\textbf{N} &
\textbf{Dur.} &
\textbf{Population} &
\textbf{Assessments} &
\textbf{Clinical characterization} &
\textbf{Access} \\

\midrule

DEPRESJON\cite{garcia2018depresjon}
\newline (2018)
\newline \textit{W} &
55 &
$\sim$2w &
Patients and controls (NO) &
MADRS &
Unipolar or bipolar depression; HC &
O\cite{data_depresjon} \\[4pt]

RADAR-MDD\cite{matcham2022remote}
\newline (2022)
\newline \textit{W, P, S} &
623 &
$\leq$2y &
Adults with MDD history (UK, ES, NL) &
PHQ-8; GAD-7; RSES &
History of recurrent MDD &
R \\[4pt]

Jang \textit{et al.}\cite{jang2024digital}
\newline (2024)
\newline \textit{W, P, S} &
43 &
Var. &
Psychiatric patients (KR) &
STAI; MDQ; panic symptom reports &
Mood and anxiety disorders, among others &
O\cite{data_jang2024} \\[4pt]

PROMPT\cite{prompt_study,prompt_data}
\newline \textit{W, P, S} &
n.r. &
1y &
Adults seeking mental health care (US) &
Daily mood ratings; symptom surveys &
Treatment-seeking cohort &
R \\[4pt]

MoMo-Mood\cite{aledavood2025multimodal}
\newline (2025)
\newline \textit{W, P, A, S} &
151 &
2w/1y$^{*}$ &
Psychiatric patients and controls (FI) &
PHQ-9; EMA &
MDD; MDE with BD or BPD; HC &
R \\[4pt]

Tracking Depression
\cite{lampe2026interindividual}
\newline (2026)
\newline \textit{W, P, S} &
300 &
90d &
Adults with current MDD (US) &
SCID-5; symptom assessments &
SCID-5-confirmed MDD &
n.r. \\[4pt]

\midrule

\rowcolor{greenbg!60}
\textbf{Neurai-VN}
\cite{cuong_q_pham_2026_24961549}
\newline (2026)
\newline \textit{W, P, S} &
100 &
15d &
Adults recruited from the general population (VN) &
PHQ-9; GAD-7; daily symptom reports; mood logs &
Psychiatrist-assigned primary diagnoses:
\textit{Dep}; \textit{Anx}; \textit{HC}; \textit{OPC} &
R\cite{cuong_q_pham_2026_24961549} \\

\bottomrule
\end{tabularx}

\vspace{5pt}

\begin{minipage}{\textwidth}
\raggedright
\scriptsize

\textbf{Notes:}
N\,=\,reported cohort size
(enrolled or retained, depending on the study);
Dur.\,=\,per-participant monitoring period;
d\,=\,days;
w\,=\,weeks;
y\,=\,years;
Var.\,=\,variable duration.
Modality and access codes follow
Table~\ref{tab:datasets}.

\smallskip
\textbf{Assessments:}
MADRS\,=\,Montgomery--{\AA}sberg Depression Rating Scale;
PHQ-8\,=\,Patient Health Questionnaire-8;
RSES\,=\,Rosenberg Self-Esteem Scale;
MDQ\,=\,Mood Disorder Questionnaire;
SCID-5\,=\,Structured Clinical Interview for DSM-5.
Other abbreviations follow Table~\ref{tab:datasets}.

\smallskip
\textbf{Clinical abbreviations:}
MDD\,=\,major depressive disorder;
MDE\,=\,major depressive episode;
BD\,=\,bipolar disorder;
BPD\,=\,borderline personality disorder;
Dep\,=\,depressive disorders;
Anx\,=\,anxiety disorders;
HC\,=\,healthy controls;
OPC\,=\,other psychiatric conditions.

\smallskip
\textbf{Countries:}
NO\,=\,Norway;
UK\,=\,United Kingdom;
ES\,=\,Spain;
NL\,=\,Netherlands;
FI\,=\,Finland;
VN\,=\,Vietnam.
Other country codes follow Table~\ref{tab:datasets}.

\smallskip
$^{*}$MoMo-Mood included a two-week multimodal
monitoring phase followed by smartphone sensing
and repeated PHQ-9 assessments for up to one year.

\end{minipage}
\end{sidewaystable}

\newpage
\begin{figure*}[t]
    \centering
    \includegraphics[width=1\linewidth]{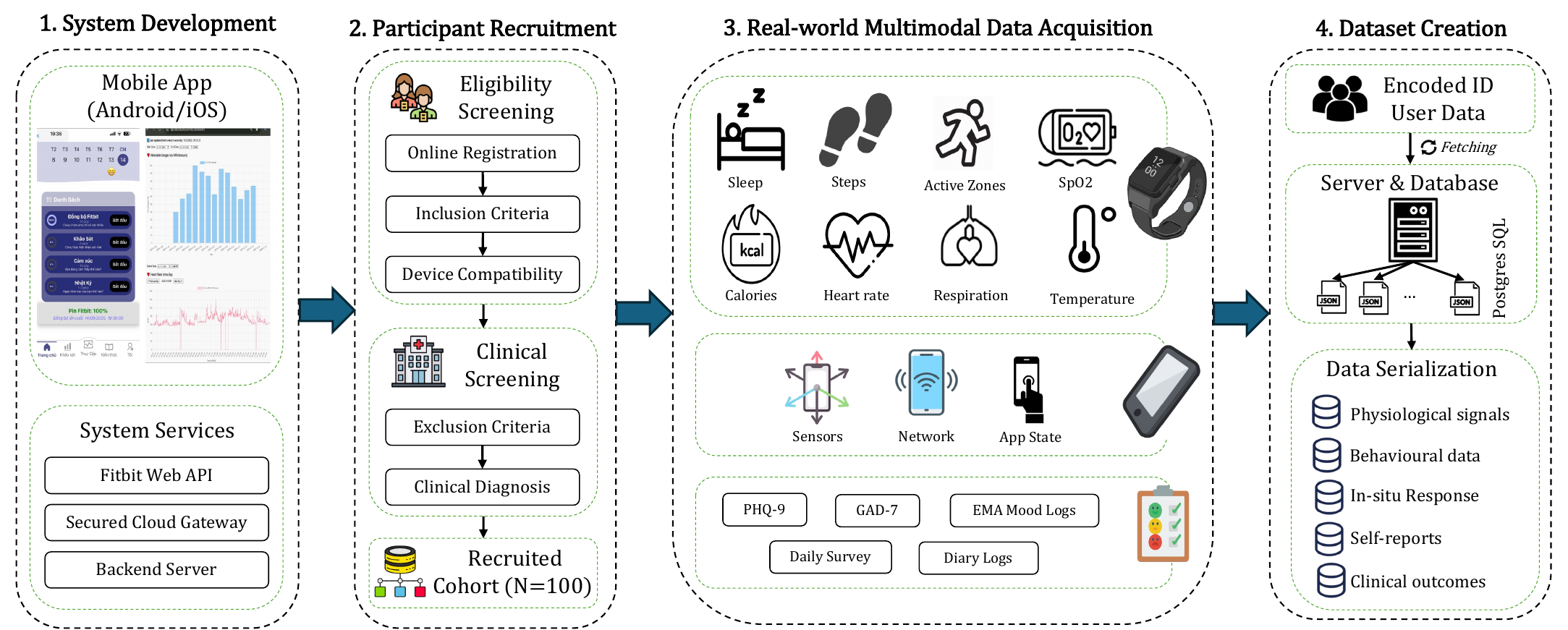}
    \caption{Workflow for constructing the Neurai-VN dataset. Numbers 1–4 indicate the sequential stages of the data collection process. First, a mobile application was developed for data acquisition. Next, participants were recruited, clinically screened for eligibility, and enrolled. Subsequently, multimodal data were collected under real-world conditions. Finally, the collected data underwent retrieval, quality control, and serialization to generate the released dataset.
    }
    \label{fig:workflow}
\end{figure*}

\section*{Methods}
\label{sec:methods}
\subsection*{Data Acquisition System} 
The study platform comprises a mobile application for multimodal data collection, a backend server for secure data transmission and storage; and an administrative dashboard for data quality monitoring. 
We developed \textit{Neurai}, a cross-platform Android and iOS application for multimodal data collection (Fig.~\ref{fig:workflow}, block 1). The user interface and study workflow were iteratively refined with feedback from mental health lived-experience advisors to improve usability and cultural approriateness.
\\ \\
\textbf{Wearable Sensing. }
Physiological and activity-related signals were passively collected from Fitbit Charge 6 devices via authenticated access to the Fitbit Web API (\url{https://www.fitbit.com/dev}) while the device was worn, with details provided in the Data Records section.
\\ \\
\textbf{Smartphone Sensing. }
    The \textit{Neurai} mobile application passively collected accelerometer, gyroscope, battery, and network data at a nominal temporal resolution of 1 second, while the application was active in the foreground. These sensing data was not collected in the background.
    Application states were recorded as discrete events, which were used to define the start and end of each period. No sensitive personal content, such as messages, call logs, or personal files, was collected.
\\ \\
\textbf{Active Assessments. }
The mobile application implemented adapted Vietnamese versions of the Patient Health Questionnaire-9 (PHQ-9) \cite{kroenke2001phq,nguyen2020reliability} and the Generalized Anxiety Disorder-7 (GAD-7) \cite{spitzer2006brief,mughal2021validation}.
These surveys assess depressive and anxiety symptom severity, respectively, and are widely used in digital mental health research \cite{koh2025digital}.
Both questionnaires were scheduled at weekly intervals (baseline, midpoint, and endpoint) during the 2 week monitoring period, providing an intermediate assessment of recent symptom severity.
Each item was rated on a 4-point scale: 
0 ({\fontencoding{T5}\selectfont \textit{Không có}}; Not at all), 
1 ({\fontencoding{T5}\selectfont \textit{Một ít}}; A little), 
2 ({\fontencoding{T5}\selectfont \textit{Nhiều}}; A lot), and 
3 ({\fontencoding{T5}\selectfont \textit{Rất nhiều}}; Very much).
Participants were also asked to complete a brief daily symptom self-report comprising the first two items from each questionnaire, presented in randomized order.
Consistent with previous digital phenotyping study \cite{currey2022digital}, this approach enabled more frequent symptom reporting while limiting participant burden.

Momentary mood were collected throughout the monitoring period via the mobile application.
Mood dimensions were rated on a bipolar Likert scale from $-2$ to $+2$, with anchors of {\fontencoding{T5}\selectfont \textit{buồn ngủ}} (sleepiness), {\fontencoding{T5}\selectfont \textit{trung lập}} (neutral), and {\fontencoding{T5}\selectfont \textit{tỉnh táo}} (arousal) for Sleepiness-Arousal (SA) measurement, and {\fontencoding{T5}\selectfont \textit{khó chịu}} (misery), {\fontencoding{T5}\selectfont \textit{trung lập}} (neutral), and {\fontencoding{T5}\selectfont \textit{hài lòng}} (pleasure) for Misery-Pleasure (MP) measurement. 
The PHQ-9, GAD-7, and daily mood log items in Vietnamese, together with their corresponding English translations, are provided in Table~\ref{tab:assessment_items}.

\begin{table}[t]
\centering
\caption{Vietnamese versions of the PHQ-9 and GAD-7 questionnaires and daily mood log, alongside their English translations.}
\label{tab:assessment_items}
\renewcommand{\arraystretch}{0.8}

\begin{tabular}{p{0.08\linewidth}|>{\fontencoding{T5}\selectfont\footnotesize}p{0.35\linewidth}|p{0.45\linewidth}}
\hline
Item & Vietnamese wording & English terms \\
\hline
PHQ-1 & \textit{Ít hứng thú hoặc thỏa mãn khi làm việc gì đó} & Little interest or pleasure in doing things
\\
\hline
PHQ-2 & \textit{Cảm thấy chán nản, buồn rầu và vô vọng} & Feeling down, depressed, or hopeless 
\\
\hline
PHQ-3 & \textit{Khó vào giấc ngủ, khó duy trì giấc ngủ hoặc ngủ quá nhiều} & Trouble falling or staying asleep, or sleeping too much 
\\
\hline
PHQ-4 & \textit{Cảm thấy mệt hoặc ít năng lượng} & Feeling tired or having little energy 
\\
\hline
PHQ-5 & \textit{Chán ăn hoặc ăn quá nhiều} & Poor appetite or overeating 
\\
\hline
PHQ-6 & \textit{Cảm thấy bản thân tệ hại hoặc bản thân thất bại hoặc khiến bản thân hoặc gia đình chán nản} & Feeling bad about yourself, or that you are a failure or you have let yourself or your family down
\\
\hline
PHQ-7 & \textit{Khó tập trung vào việc đang làm, ví dụ đọc sách, đọc báo hoặc xem ti vi} & Trouble concentrating on things, such as reading the newspaper or watching television
\\
\hline
PHQ-8 & \textit{Vận động hoặc nói rất chậm đến mức người khác nhận thấy sự khác biệt; hoặc cảm thấy bồn chồn, bứt rứt đến mức đi tới đi lui nhiều hơn bình thường} & Moving or speaking so slowly that other people could have notice, being so fidgety or restless that you have been moving around a lot more than usual
\\
\hline
PHQ-9 & \textit{Có suy nghĩ rằng tốt hơn mình nên chết đi hoặc suy nghĩ về việc tự làm tổn thương bản thân} & Thoughts that you would be better off dead or of hurting
yourself in some way
\\
\hline
GAD-1 & \textit{Cảm thấy căng thẳng, lo lắng hoặc bất an} & Feeling nervous, anxious, or on edge 
\\
\hline
GAD-2 & \textit{Không thể dừng lại hoặc kiểm soát lo lắng} & Not being able to stop or control worrying 
\\
\hline
GAD-3 & \textit{Lo lắng quá nhiều về những thứ khác nhau} & Worrying too much about different things 
\\
\hline
GAD-4 & \textit{Gặp khó khăn trong việc thư giãn} & Trouble relaxing 
\\
\hline
GAD-5 & Bồn chồn đến mức khó ngồi yên & Being so restless that it is hard to sit still 
\\
\hline
GAD-6 & \textit{ Trở nên dễ khó chịu hoặc cáu kỉnh} & Becoming easily annoyed or irritable 
\\
\hline
GAD-7 & \textit{Cảm thấy sợ hãi như thể điều gì đó khủng khiếp có thể xảy ra} & Feeling afraid as if something awful might happen 
\\
\hline
SA & \textit{Mức độ buồn ngủ - tỉnh táo} & Sleepiness--arousal level 
\\
\hline
MP & \textit{Mức độ khó chịu - hài lòng} & Misery--pleasure level 
\\
\hline
\end{tabular}
\end{table}

\newpage
\subsection*{Study Participants}
\begin{table*}[t]
\centering
\fontsize{8}{10}\selectfont
\caption{Inclusion and exclusion criteria for participant recruitment.}
\label{tab:eligibility}
\renewcommand{\arraystretch}{1.1}

\begin{tabularx}{\textwidth}{
>{\raggedright\arraybackslash}p{0.30\textwidth}
>{\raggedright\arraybackslash}X
}
\toprule
\textbf{Category} & \textbf{Description} \\
\midrule

\multicolumn{2}{l}{\textbf{Inclusion Criteria}} \\
\midrule
Age &
18–50 years. \\

Nationality &
Vietnamese citizen. \\

Language requirement &
Able to read and write Vietnamese fluently. \\

Technology requirement &
Own and regularly use a compatible smartphone (Android 14.0 or later or iOS 16.4 or later). \\

\midrule
\multicolumn{2}{l}{\textbf{Exclusion Criteria}} \\
\midrule
General  &
Any of the following:
{\fontsize{8}{10}\selectfont

\begin{itemize}[noitemsep, topsep=2pt]
    \item Dementia.
    \item Schizophrenia or other psychotic disorders.
    \item Pregnancy.
    \item Significant visual or hearing impairment.
    \item Clinically significant cardiopulmonary disease as determined by the study physician.
    \item Medical or psychiatric conditions that may affect the ability to complete study procedures.
\end{itemize}
}
\\
\bottomrule
\end{tabularx}
\end{table*}
\textbf{Ethics Approval.}
This study was approved by the Institutional Review Board of Nguyen Tri Phuong Hospital, Ho Chi Minh City, Vietnam (Approval Nos. 1387/NTP-HĐĐĐ and 1996/NTP-HĐĐĐ for data collection at Nguyen Tri Phuong Hospital and Menthy Clinic, respectively).
All participants provided written consent after being informed about the study procedures, data collected, potential risks, and their right to withdraw at any time without penalty.
\\ \\
\textbf{Recruitment.}
Participants were voluntarily recruited via online forms distributed through social media advertisements and affiliated clinical partner units.
A total of 209 individuals, including 140 females, registered for the study and underwent recruitment (Fig.~\ref{fig:workflow}, block 2).
All registrants were initially pre-screened for eligibility according to the inclusion criteria (Table~\ref{tab:eligibility}).
\\ \\
\textbf{Clinical Assessment.}
In-person clinical evaluation were performed at Nguyen Tri Phuong Hospital and Menthy Clinics, both located in Ho Chi Minh City, Vietnam. 
Licensed psychiatrists assessed participants against the exclusion criteria during the clinical assessment (Table~\ref{tab:eligibility}).
Individuals who missed the assessment or met any exclusion criteria were not enrolled.
Eligible individuals subsequently underwent a DSM-5-based clinical assessment by a psychiatrist \cite{doi:10.1176/appi.books.9780890425787}.
Based on this assessment, participants were assigned to one of four mutually exclusive groups: depressive disorders (\textit{Dep}), anxiety disorders (\textit{Anx}), healthy controls (\textit{HC}), or other psychiatric conditions (\textit{OPC}).
\textcolor{black}{
Participants with co-occurring psychiatric disorders were not excluded solely on the basis of comorbidity and were assigned to a single group based on the psychiatrist's clinical judgment of the primary diagnosis.
Individuals for whom a primary diagnosis could not be established were not enrolled.
PHQ-9 and GAD-7 scores were not used to determine study group.
}
The \textit{OPC} group comprised participants whose primary psychiatric diagnosis was neither a depressive nor an anxiety disorder.
\textcolor{black}{Recruitment of healthy controls was closed once the recruitment target for this group had been reached.}

\begin{table*}[t]
\centering
\fontsize{8}{10}\selectfont
\begin{threeparttable}
\caption{Demographic characteristics across study groups.}
\label{tab:cohort_demographic}
\renewcommand{\arraystretch}{1.2}

\begin{tabular}{
p{0.23\textwidth}
>{\centering\arraybackslash}p{0.14\textwidth}
>{\centering\arraybackslash}p{0.14\textwidth}
>{\centering\arraybackslash}p{0.14\textwidth}
>{\centering\arraybackslash}p{0.14\textwidth}
}
\toprule
    \textbf{Study Group}\tnote{1} & \textit{Dep} & \textit{Anx} & \textit{HC} & \textit{OPC} \\
     & (n = 43) & (n = 18) & (n = 31) & (n = 8) \\
    \midrule
    \textbf{Age} &  &  &  &  \\
    \quad Min \& Max & 19 \& 38 & 21 \& 41 & 20 \& 42 & 21 \& 30 \\
    \quad Mean $\pm$ Std & 26.16 $\pm$ 4.39 & 26.17 $\pm$ 4.39 & 26.87 $\pm$ 5.3 & 24.75 $\pm$ 3.49 \\
    \midrule
    \textbf{Gender (N)} & & & & \\
    \quad Male & 13 & 5 & 15 & 2 \\
    \quad Female & 30 & 13 & 16 & 6 \\
    \midrule
    \textbf{Psychiatric History}\tnote{2} &  &  &  &  \\
    \quad Yes & 18 & 9 & 1 & 4 \\
    \quad No & 23 & 9 & 30 & 4 \\
    \quad Unknown & 2 & -- & -- & -- \\
    \midrule
    \textbf{Medication}\tnote{3} &  &  &  &  \\
    \quad Ongoing treatment & 14 & 5 & -- & 2 \\
    \quad No Use & 29 & 13 & 31 & 4 \\
    \quad Unknown & -- & -- & -- & 2 \\
    \midrule
    \textbf{Self-reports}\tnote{4} & & & & \\
    \quad Baseline PHQ-9 & 12.58 ± 4.87 & 8.44 ± 4.45 & 4.43 ± 3.08 & 10.12 ± 3.52 \\
    \quad Baseline GAD-7 & 9.36 ± 4.54 & 8.17 ± 4.58 & 2.38 ± 2.80 & 8.50 ± 6.28 \\
    \botrule
    \end{tabular}

    \begin{tablenotes}[flushleft]
    \footnotesize
    \item[1] n = number of participants in each group.
    
    \item[2]Psychiatric history from clinical records: Yes = documented psychiatric diagnosis; No = no documented psychiatric diagnosis; Unknown = unavailable.
    
    \item[3]Psychotropic medication at sample collection: Ongoing treatment = active use; No use = no psychotropic medication; Unknown = unavailable.
    
    \item[4]Values are presented as mean $\pm$ SD across participants within each group, using the first available PHQ-9 and GAD-7 assessment for each participant.
    \end{tablenotes}
    
\end{threeparttable}
\end{table*}

\subsection*{Data Collection} 
\textbf{Study Onboarding. }
Of the 209 registrants, 115 (76 females) proceeded to onboarding. 
\textcolor{black}{The remaining 94 registrants were not enrolled because the recruitment target for the healthy control group had been reached, one or more exclusion criteria were met, or the clinical assessment was not attended.}
Participants attended an in-person onboarding session lasting approximately one hour. The research team introduced the study objectives, data collection protocol, the types of data to be collected, the potential risks associated with participation (including data privacy concerns), and the privacy and data security measures implemented to mitigate these risks.
Participants then provided IRB-approved written informed consent before data collection. Each was assigned a unique anonymized identifier and a Google account for data synchronization throughout the study.
Trained research staff installed the \textit{Neurai} application, provided a Fitbit Charge 6 with usage instructions, and verified device pairing.
\\ \\
\textbf{Monitoring Protocol. }
Data collection took place between July 24, 2025, and January 21, 2026. Monitoring began the day after the introductory session. Following onboarding, each individual completed at least 15 days of monitoring under naturalistic conditions (Fig.~\ref{fig:workflow}, block 3). 
Participants were instructed to wear the Fitbit tracker as continuously as feasible, including during sleep, \textcolor{black}{but could temporarily remove it for battery charging or personal comfort. and charging. A technical support team was available throughout the two-week monitoring period to assist participants with device-related issues through direct communication with the research team.}
All self-report questionnaires and mood logs were completed using the \textit{Neurai} application.
The planned monitoring period was two weeks for all participants, irrespective of diagnostic group.
Some participants continued wearing the Fitbit tracker beyond the planned monitoring period because of delays in device return.
Valid data collected during these extended monitoring periods were retained in the released dataset.
At study completion, participants returned the wearable devices, uninstalled the application, signed a completion form. \textcolor{black}{The study covered the cost of the clinical assessment, and participants received additional compensation of 500,000 VND for study participation.} For those lost to follow-up, data collected before discontinuation were retained in accordance with the approved informed consent.

Among the 115 onboarded participants, 15 discontinued participation on the orientation day due to smartphone incompatibility with the study application or Fitbit tracker, or for personal reasons.
The final dataset comprises 100 participants (65 females) who completed the monitoring period.
Table~4 summarizes their demographic and clinical characteristics.
Table~\ref{tab:cohort_demographic} summarizes their demographic and clinical characteristics. 
Across all participants, the mean age was 26.1 years (SD = 4.6; range, 19--42). Sex was recorded from clinical assessment records based on participants' official identification documents.
\\ \\
\textbf{Data Management and Processing.}
Collected data from wearable devices, smartphones, self-reports, and clinical assessments were stored and managed through a centralized PostgreSQL database (Fig.~\ref{fig:workflow}, block 4). 
Personally identifiable information was stored separately from research data to protect participant privacy. 
Data were maintained on a secured institutional server, and dataset generation was performed using de-identified records in accordance with the approved ethical protocol. 

The database structure supported both structured and semi-structured data, with JSON fields used to represent hierarchical records. 
A quality-control pipeline was implemented to identify and exclude duplicate records, records with missing required fields, and records affected by incomplete synchronization. The resulting curated data were transformed into standardized formats to generate the released dataset.

\newpage
\section*{Data Records}
\label{sec:data_records}
The Neurai-VN dataset\cite{cuong_q_pham_2026_24961549} has been deposited in Zenodo and is available under controlled access at \url{https://doi.org/10.5281/zenodo.24961549}. The access procedure and conditions of use are described in the Usage Notes section. 

\subsection*{Data Organization}
The dataset is distributed as CSV exports, and organized into two main directories:
\begin{itemize}
    \item Folder \texttt{metadata/} contains a demographic information file (\texttt{study\_info.csv}) and a annotation file (\texttt{annotation.csv}).

    \item Folder \texttt{participant/} contains a separate de-identified folder for each participant (e.g., \texttt{P0001}). Each folder stores 17 CSV files organized into three sub-folders:
    \begin{itemize}
        \item \texttt{wearable/}: contains 8 CSV files of wearable-derived data.
        \item \texttt{smartphone/}: contains 5 CSV files of smartphone-derived data.
        \item \texttt{self\_report/}: contains 4 CSV files of active assessments.
    \end{itemize}
\end{itemize}
\begin{figure*}[h]
    \centering
    \includegraphics[width=0.95\linewidth]{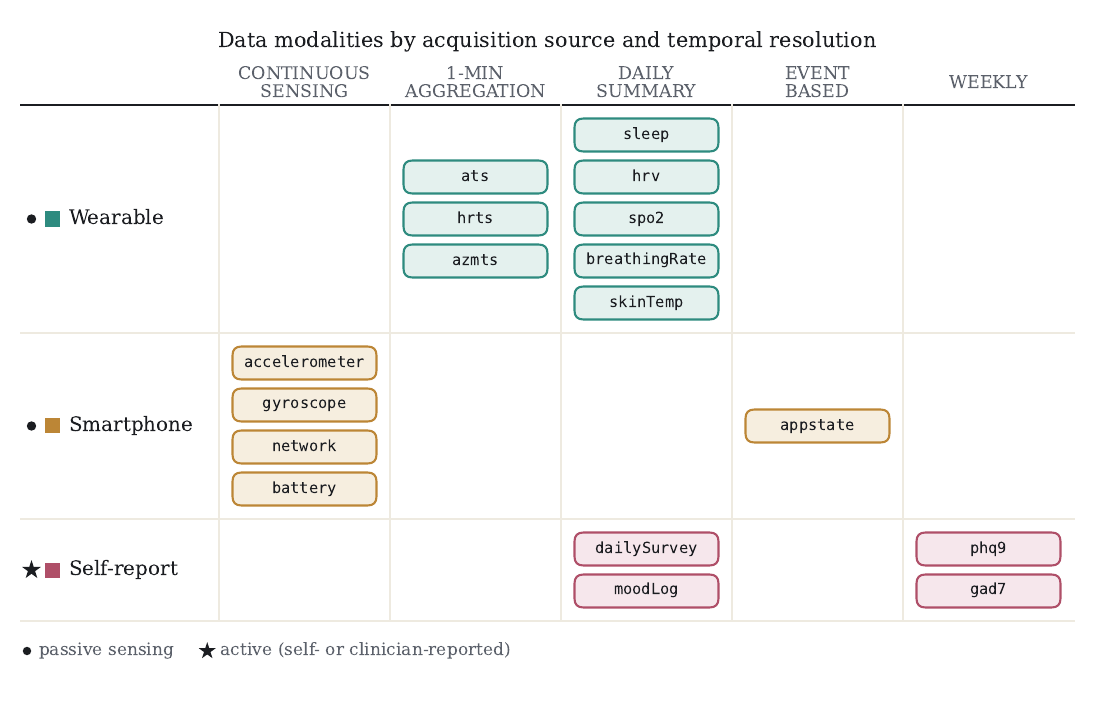}
    \caption{The taxonomy of data modalities including wearable signals, smartphone data, and self-reports. Modalities are illustrated by data acquisition source and different temporal resolutions.}

    \label{fig:data_structure}
\end{figure*}
Each CSV file includes the common columns \texttt{timestamp} and \texttt{public\_id}, followed by modality-specific channels. All timestamps are reported in local time.
Fig.~\ref{fig:data_structure} provides the taxonomy of the collected data modalities, grouped by data acquisition source and their temporal resolutions, spanning continuous sensing, 1-min and daily aggregations, event-based, and weekly summaries.

\begin{table}[!hbp]
\centering
\small
\setlength{\tabcolsep}{4pt}
\renewcommand{\arraystretch}{0.76}
\caption{Overview of passive sensing data records in the Neurai-VN dataset.}
\label{tab:passive_modality}

\begin{tabular}
{@{}p{2.2cm}|p{1.1cm}|p{3.4cm}|p{0.9cm}|p{4.2cm}@{}}
\toprule
\textbf{File suffix\tnote{1}} & \textbf{TR}\tnote{2} & \textbf{Channel} & \textbf{Type} & \textbf{Description} \\
\midrule

\multicolumn{5}{l}{\emph{Wearable sensing } (Folder \texttt{wearable/})}\\
\midrule

\texttt{azmts} & 1-min & \texttt{azmts} & \texttt{float} & Active-zone duration (min) \\
\midrule

\texttt{hrts} & 1-min & \texttt{hrts} & \texttt{float} & Intraday heart rate (bpm) \\
\midrule

\multirow{8}{*}{\texttt{ats}}
& \multirow{8}{*}{1-min}
& \texttt{ats\_full} & \texttt{float} & Overall activity metrics \\
& & \texttt{ats\_c} & \texttt{float} & Calories burned (kcal) \\
& & \texttt{ats\_d} & \texttt{float} & Distance traveled (km) \\
& & \texttt{ats\_s} & \texttt{int} & Step count (steps) \\
& & \texttt{ats\_ms} & \texttt{float} & Sedentary duration (min) \\
& & \texttt{ats\_mla} & \texttt{float} & Light activity duration (min) \\
& & \texttt{ats\_mfa} & \texttt{float} & Fairly active time (min) \\
& & \texttt{ats\_mva} & \texttt{float} & Very active time (min) \\
\midrule

\texttt{breathingRate} & Daily & \texttt{breathingRate} & \texttt{float} & Sleep breathing rate (bpm) \\
\midrule

\multirow{3}{*}{\texttt{spo2}}
& \multirow{3}{*}{Daily}
& \texttt{avg\_spo2} & \texttt{float} & Mean sleep SpO$_2$ (\%) \\
& & \texttt{min\_spo2} & \texttt{float} & Minimum sleep SpO$_2$ (\%) \\
& & \texttt{max\_spo2} & \texttt{float} & Maximum sleep SpO$_2$ (\%) \\
\midrule

\multirow{2}{*}{\texttt{hrv}}
& \multirow{2}{*}{Daily}
& \texttt{dailyRmssd} & \texttt{float} & Daily RMSSD (ms) \\
& & \texttt{deepRmssd} & \texttt{float} & Deep-sleep RMSSD (ms) \\
\midrule

\texttt{skinTemp} & Daily & \texttt{nightlyRelative} & \texttt{float} & Skin temp. deviation ($^\circ$C) \\
\midrule

\multirow{6}{*}{\texttt{sleep}}
& \multirow{6}{*}{Daily}
& \texttt{total\_minutes\_asleep} & \texttt{float} & Total sleep duration (min) \\
& & \texttt{total\_time\_in\_bed} & \texttt{float} & Time in bed (min) \\
& & \texttt{total\_minutes\_deep} & \texttt{float} & Deep sleep duration (min) \\
& & \texttt{total\_minutes\_light} & \texttt{float} & Light sleep duration (min) \\
& & \texttt{total\_minutes\_rem} & \texttt{float} & REM sleep duration (min) \\
& & \texttt{total\_minutes\_wake} & \texttt{float} & Wake duration (min) \\
\midrule

\multicolumn{5}{l}{\emph{Smartphone sensing during active use} (Folder \texttt{smartphone/})}\\
\midrule

\multirow{3}{*}{\texttt{accelerometer}}
& \multirow{3}{*}{1-sec}
& \texttt{accel\_x} & \texttt{float} & X-axis acceleration (m/s$^2$) \\
& & \texttt{accel\_y} & \texttt{float} & Y-axis acceleration (m/s$^2$) \\
& & \texttt{accel\_z} & \texttt{float} & Y-axis acceleration (m/s$^2$) \\
\midrule

\multirow{3}{*}{\texttt{gyroscope}}
& \multirow{3}{*}{1-sec}
& \texttt{gyro\_x} & \texttt{float} & X-axis rotation rate (rad/s) \\
& & \texttt{gyro\_y} & \texttt{float} & Y-axis rotation rate (rad/s) \\
& & \texttt{gyro\_z} & \texttt{float} & Z-axis rotation rate (rad/s) \\
\midrule

\multirow{2}{*}{\texttt{battery}}
& \multirow{2}{*}{1-sec}
& \texttt{level} & \texttt{float} & Battery level range 0--1 \\
& & \texttt{state} & \texttt{int} & Charging state \\
\midrule

\multirow{3}{*}{\texttt{network}}
& \multirow{3}{*}{1-sec}
& \texttt{type} & \texttt{str} & Network type \\
& & \texttt{isConnected} & \texttt{bool} & Connection status \\
& & \texttt{isInternetReachable} & \texttt{bool} & Internet status \\
\midrule

\texttt{appState} & Event & \texttt{appstate} & \texttt{str} & Application state \\

\bottomrule
\end{tabular}

\vspace{2pt}

\begin{tablenotes}[flushleft]
    \footnotesize
    \item[1] Files follow the naming convention \texttt{<public\_id>\_<suffix>.csv} (e.g., \texttt{P0001\_azmts.csv}).
    
    \item[2] TR = Temporal Resolution; Daily = Daily summary, Event = Event-based.
    
    
    
\end{tablenotes}

\end{table}

\newpage
\subsection*{Data Modalities}
\textbf{Overview. }
Table~\ref{tab:passive_modality} summarizes the wearable and smartphone sensing data files, including their temporal resolutions, channel names, data types, and descriptions.
Wearable data are provided at minute-level (1-min) or daily resolution.

Smartphone data are recorded during active smartphone use and are provided at second-level (1-sec) resolution or as event-based records. 
The \texttt{state} channel in the \texttt{battery} file uses integer codes of 1, 2, and 3 to represent unplugged, charging, and fully charged states, respectively. The \texttt{type} channel in the \texttt{network} file indicates the network connection type as \texttt{WIFI} or \texttt{CELLULAR}. The \texttt{appState} channel records application states as \texttt{BACKGROUND}, \texttt{ACTIVE}, or \texttt{INACTIVE}.
A data dictionary documenting the wearable and smartphone sensing data files is provided in the GitHub repository.

\begin{table}[t]
\centering
\small
\setlength{\tabcolsep}{4pt}
\renewcommand{\arraystretch}{0.76}
\caption{Overview of active assessment data in the Neurai-VN dataset.}
\label{tab:active_modality}

\begin{tabular}{@{}p{2.2cm}|p{1.1cm}|p{3.4cm}|p{0.9cm}|p{4.2cm}@{}}
\toprule
\textbf{File suffix\tnote{1}} & \textbf{TR\tnote{2}} & \textbf{Channel} & \textbf{Type} & \textbf{Description} \\
\midrule

\multicolumn{5}{l}{\emph{Active Assessment} (Folder \texttt{self\_report/})} \\
\midrule

\multirow{8}{*}{\texttt{gad7}}
& \multirow{8}{*}{Weekly}
& \texttt{gad.q1} & \texttt{int} & GAD-7 Item 1 score (0--3) \\
& & \texttt{gad.q2} & \texttt{int} & GAD-7 Item 2 score (0--3) \\
& & \texttt{gad.q3} & \texttt{int} & GAD-7 Item 3 score (0--3) \\
& & \texttt{gad.q4} & \texttt{int} & GAD-7 Item 4 score (0--3) \\
& & \texttt{gad.q5} & \texttt{int} & GAD-7 Item 5 score (0--3) \\
& & \texttt{gad.q6} & \texttt{int} & GAD-7 Item 6 score (0--3) \\
& & \texttt{gad.q7} & \texttt{int} & GAD-7 Item 7 score (0--3) \\
& & \texttt{gad7\_total} & \texttt{int} & GAD-7 score (0--21) \\
\midrule

\multirow{10}{*}{\texttt{phq9}}
& \multirow{10}{*}{Weekly}
& \texttt{phq.q1} & \texttt{int} & PHQ-9 Item 1 score (0--3) \\
& & \texttt{phq.q2} & \texttt{int} & PHQ-9 Item 2 score (0--3) \\
& & \texttt{phq.q3} & \texttt{int} & PHQ-9 Item 3 score (0--3) \\
& & \texttt{phq.q4} & \texttt{int} & PHQ-9 Item 4 score (0--3) \\
& & \texttt{phq.q5} & \texttt{int} & PHQ-9 Item 5 score (0--3) \\
& & \texttt{phq.q6} & \texttt{int} & PHQ-9 Item 6 score (0--3) \\
& & \texttt{phq.q7} & \texttt{int} & PHQ-9 Item 7 score (0--3) \\
& & \texttt{phq.q8} & \texttt{int} & PHQ-9 Item 8 score (0--3) \\
& & \texttt{phq.q9} & \texttt{int} & PHQ-9 Item 9 score (0--3) \\
& & \texttt{phq9\_total} & \texttt{int} & PHQ-9 score (0--27) \\
\midrule

\multirow{6}{*}{\texttt{dailySurvey}}
& \multirow{6}{*}{Daily}
& \texttt{phq.q1} & \texttt{int} & PHQ-9 item score (0--3) \\
& & \texttt{phq.q2} & \texttt{int} & PHQ-9 item score (0--3) \\
& & \texttt{gad.q1} & \texttt{int} & GAD-7 item score (0--3) \\
& & \texttt{gad.q2} & \texttt{int} & GAD-7 item score (0--3) \\
& & \texttt{phq2\_score} & \texttt{int} & Sum of two PHQ items (0--6) \\
& & \texttt{gad2\_score} & \texttt{int} & Sum of two GAD items (0--6) \\
\midrule

\multirow{2}{*}{\texttt{moodLog}}
& \multirow{2}{*}{Daily}
& \texttt{miserypleasure} & \texttt{int} & 5-scale rating ($-2$ to $+2$) \\
& & \texttt{sleepinessarousal} & \texttt{int} & 5-scale rating ($-2$ to $+2$) \\
\bottomrule

\end{tabular}

\vspace{2pt}
\begin{tablenotes}[flushleft]
    \footnotesize
    \item[1] Files follow the naming convention \texttt{<public\_id>\_<suffix>.csv} (e.g., \texttt{P0001\_gad7.csv}).
    
    \item[2] TR = temporal resolution; Weekly = weekly assessment;
Daily = daily assessment; 
\end{tablenotes}
\end{table}
Table~\ref{tab:active_modality} summarizes the self-report data files, including assessment frequencies, channel names, data types, and descriptions.
Weekly administration of the PHQ-9 and GAD-7 with a two-week recall period results in overlapping recall windows.
Scores should therefore be interpreted as repeated reports of recent symptoms rather than assessments of distinct weeks.
The baseline and midpoint recall windows include periods before monitoring, which should be considered when aligning questionnaire scores with passive sensing data.
The response options differ from the standard frequency-based options \cite{kroenke2001phq,spitzer2006brief}.
Comparability with standard questionnaire scores and the applicability of established clinical cutoffs were not evaluated in this study.

\begin{table}[t]
\centering
\small
\setlength{\tabcolsep}{4pt}
\renewcommand{\arraystretch}{1.0}
\caption{Overview of participant metadata and clinical
annotations in the Neurai-VN dataset.}
\label{tab:metadata}

\begin{tabular}
{@{}p{2cm}|p{2.5cm}|p{1cm}|p{6cm}@{}}
\toprule
\textbf{File suffix\tnote{1}} &
\textbf{Channel\tnote{2}} &
\textbf{Type} &
\textbf{Description} \\
\midrule

\multicolumn{4}{l}{\emph{Participant metadata} (Folder \texttt{metadata/})} \\
\midrule

\texttt{study\_info}

& \texttt{gender}
& \texttt{str}
& Recorded sex (M/F) \\

& \texttt{age}
& \texttt{int}
& Participant age (years) \\

& \texttt{history\_psy}
& \texttt{str}
& History of psychiatric consultations \\

& \texttt{drug\_use}
& \texttt{str}
& Medication use status \\

& \texttt{date\_clinic\_1}
& \texttt{date}
& Date of the first clinical assessment \\

& \texttt{date\_enrollment}
& \texttt{date}
& Date of study enrollment \\

& \texttt{date\_start\_data}
& \texttt{date}
& Start date of data collection \\

& \texttt{date\_end\_data}
& \texttt{date}
& End date of data collection \\

\midrule
\multicolumn{4}{l}{\emph{Clinical annotations} (Folder \texttt{annotation/})} \\
\midrule

\texttt{annotation}

& \texttt{label}
& \texttt{str}
& Psychiatrist-assigned group label \\

\bottomrule
\end{tabular}
\begin{tablenotes}[flushleft]
    \footnotesize    
    \item[1] Files follow the naming convention \texttt{<suffix>.csv} (e.g., \texttt{study\_info.csv}).
    
    \item[2] \texttt{history\_psy} and \texttt{drug\_use} returns \texttt{YES}/\texttt{NO}/\texttt{UNKNOWN}; \texttt{label} returns \texttt{Control}/\texttt{Depression}/\texttt{Anxiety}/\texttt{OPC}.
    
    
\end{tablenotes}
\end{table}

\begin{figure*}[h]
    \centering
    \includegraphics[width=\linewidth]{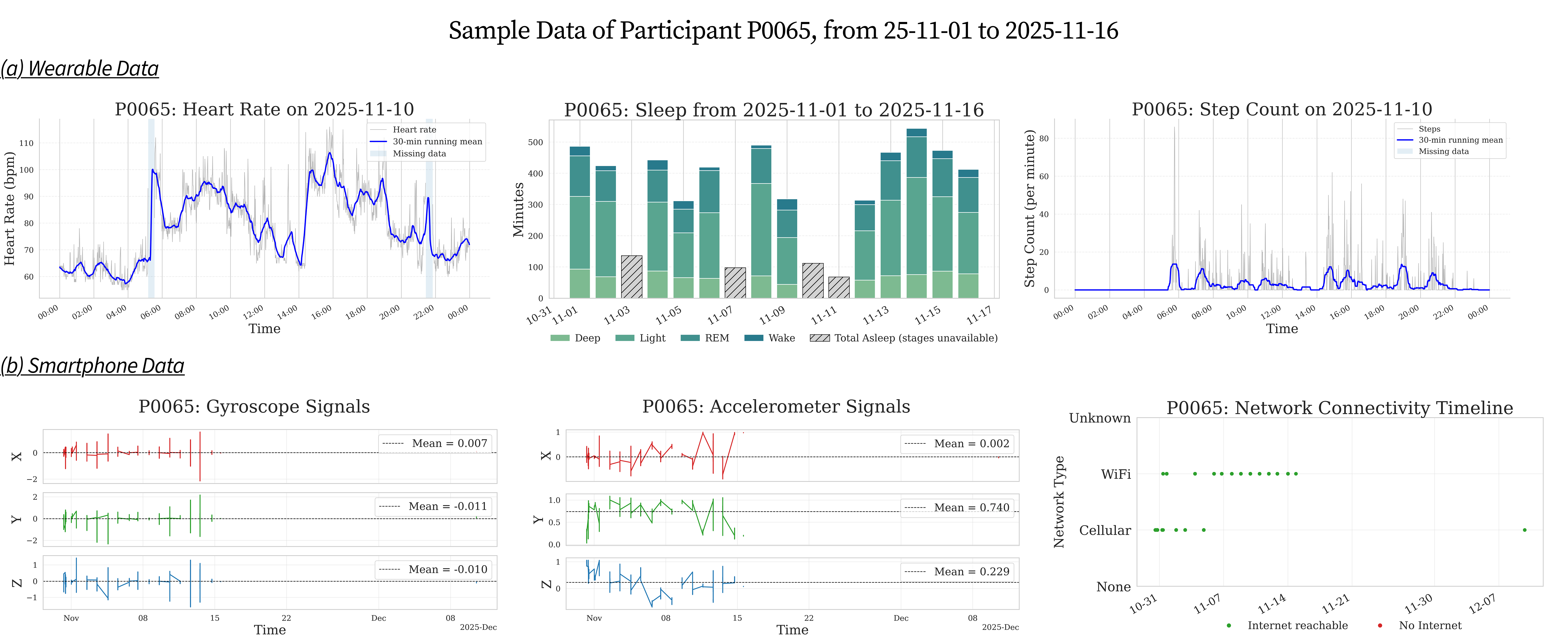}
    \caption{Example of passive sensing data collected from participant P0065 between November 1 and November 16, 2025.
    \textcolor{black}{The top row shows wearable-derived measurements: heart rate and step count as line plots for November 10, 2025, and daily sleep duration by stage as a stacked bar chart.
    The bottom row shows smartphone sensing data: gyroscope and accelerometer measurements along the three spatial axes as separate time-series line plots for a single day, and network connectivity types as discrete observations over time.}}

    \label{fig:data_sample}
\end{figure*}

The \texttt{metadata/} folder contains a  cohort-level
metadata file (\texttt{study\_info.csv}) and a clinical annotation file (\texttt{annotation.csv}).
Both files can be linked using the unique participant identifier (\texttt{public\_id}).
An overview of the fields and their descriptions is provided in Table~\ref{tab:metadata}.
\\ \\
\noindent
\textbf{Data sample.}
Fig.~\ref{fig:data_sample} presents a representative passive sensing data record collected from participant P0065 over a two-week period. 

\section*{Technical Validation}
\label{sec:technical_validation}
\subsection*{Wearable Data Completeness}
\begin{figure}[h]
    \centering
        \includegraphics[width=0.9\linewidth]{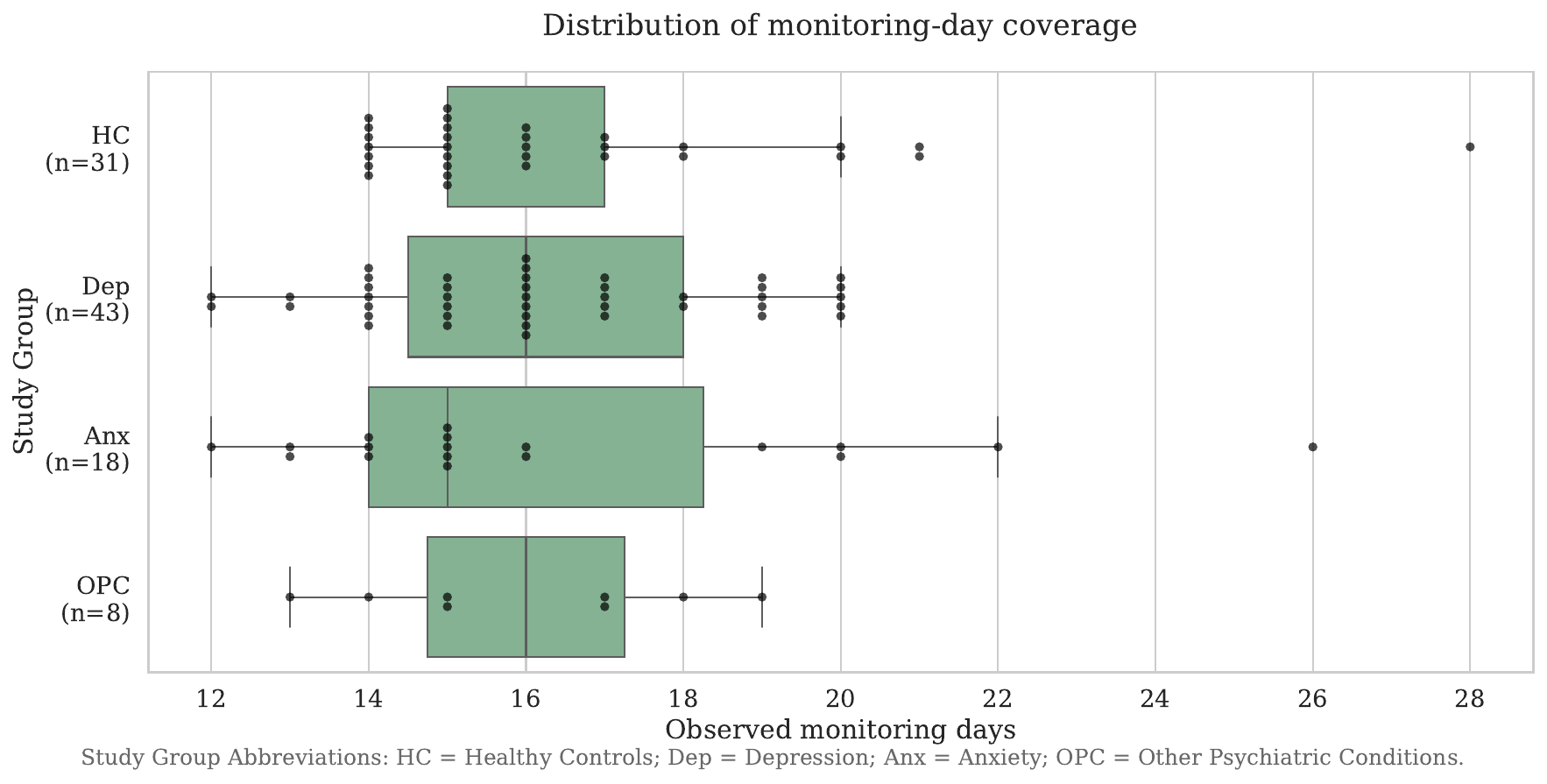}
        \caption{
        Distribution of monitoring-day coverage across study groups, defined as the number of days with recorded heart-rate data per participant. Each point represents one participant.
        }
    \label{fig:techval_monitoring}
\end{figure}

\textbf{Monitoring-day coverage. }
Coverage was quantified as the number of days with recorded heart rate data per participant, \textcolor{black}{serving as a proxy for device wear.}
Coverage distributions across participant groups are presented in Fig.~\ref{fig:techval_monitoring}.
Overall, the final dataset comprises 1730 participant-day records after quality control.
Individual monitoring-day coverage ranged from 12 to 28 days, reflecting variability in recorded data coverage and extensions beyond the planned 15-day monitoring period.
\\
\textbf{Within-day recording completeness.}
\textcolor{black}{Daily heart-rate recording completeness was quantified for each participant-day as the percentage of expected minute-level records containing valid heart-rate values}.
Given the heart rate data was sampled at 1-min resolution, recording completeness for participant-day \(d\) was calculated as
\begin{equation}
    \text{Completeness}(d) = \frac{N_{\text{collected}}(d)}{1440} \times 100,
\end{equation}
where \(N_{\text{collected}}(d)\) denotes the number of valid heart-rate samples recorded on day \(d\).
%

\begin{figure}[t]
    \centering
        \includegraphics[width=0.8\linewidth]{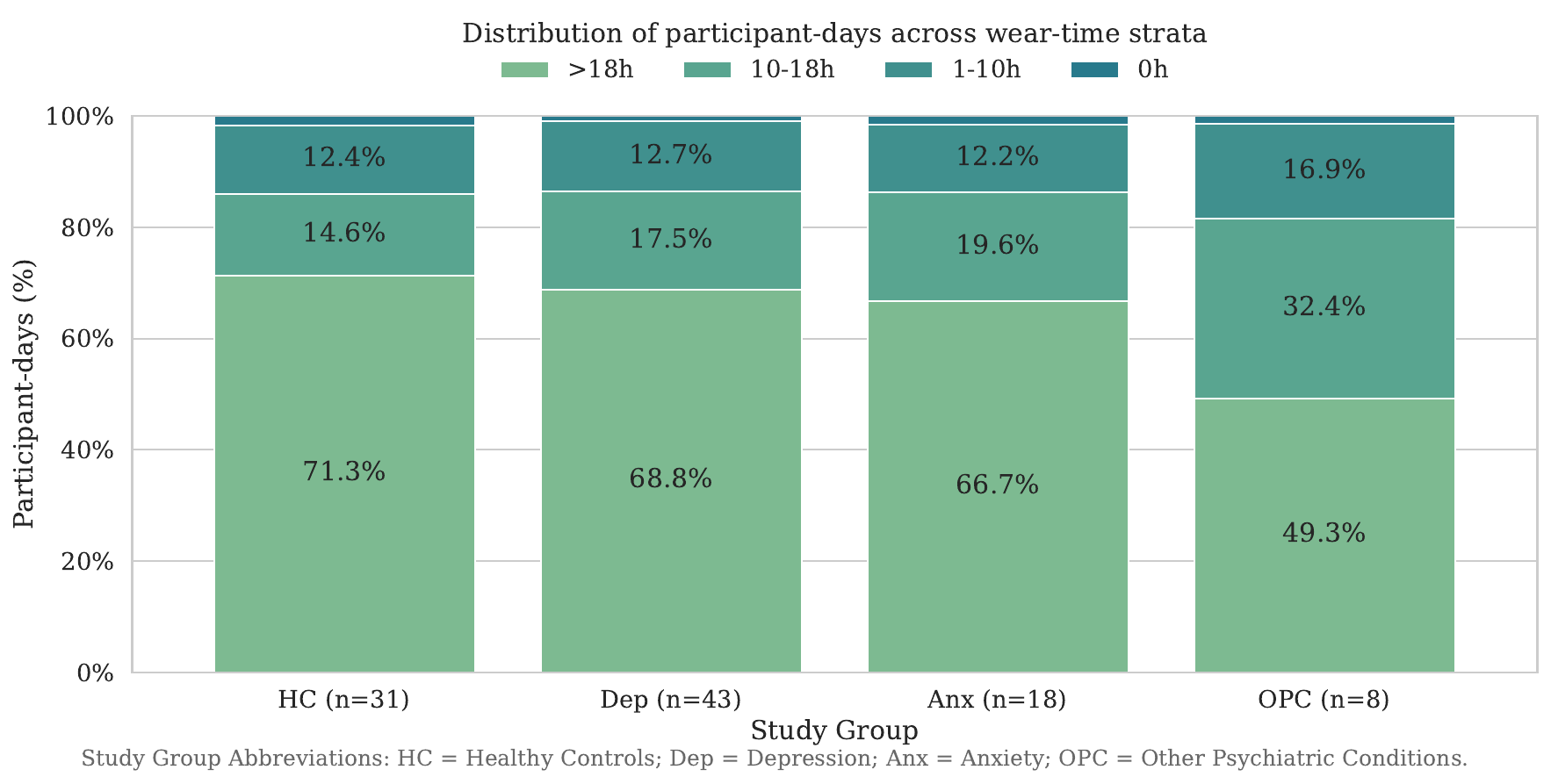}
        \caption{
            Distribution of daily heart-rate recording duration across wear-time strata and study groups. Bars represent the proportion of participant-days in each stratum.
            }

    \label{fig:techval_withinday}
\end{figure}

Based on the cumulative duration of valid heart-rate recordings, participant-days were classified into four completeness levels: \textit{high} ($\geq$18 hours), \textit{moderate} (10 to $<$18 hours), \textit{low} (1 to $<$10 hours), and \textit{very low} ($<$1 hour) (Fig.~\ref{fig:techval_withinday}).
Across the four participant groups, the unweighted mean of the group-level proportions was 64\% for high recording completeness and 21\% for moderate recording completeness.
The proportion in the \textit{high} stratum was highest in the \textit{HC} group (71.3\%) and \textcolor{black}{the lowest in the \textit{OPC} group (49.3\%)}.
Incomplete recordings may partly reflect temporary device removal for comfort or battery charging, as well as variations in participants' daily routines.
The specific causes of recording gaps were not determined.

\subsection*{Temporal Stability of Wearable-Derived Summary Features}
Temporal stability was quantified using the Intraclass Correlation Coefficient (ICC) across repeated daily measurements, based on between- and within-subject variance components \cite{koo2016guideline}. 
Table \ref{tab:technical_validation} summarizes ICC estimates across features over monitoring period.
ICC estimates varied across features, reflecting differences in relative temporal stability and within-subject variability.

\begin{table}[h]
\caption{
Temporal characteristics of wearable-derived daily summary features over monitoring period.
ICC(3,1) estimates are based on between- and within-subject variance components, with 95\% confidence intervals obtained by bootstrap resampling.
}

\label{tab:technical_validation}
\centering
\renewcommand{\arraystretch}{0.9} 
\setlength{\tabcolsep}{3pt} 
\normalsize
\begin{tabularx}{\textwidth}{Xcc}
\toprule
\textbf{Wearable-derived daily summary features} & \textbf{ICC} & \textbf{95\% CI} \\
\midrule
\texttt{breathing\_rate} & 0.82 & [0.77,0.86] \\
\texttt{dailyRmssd} & 0.67 & [0.60,0.74] \\
\texttt{deepRmssd} & 0.70 & [0.60,0.78] \\
\texttt{total\_minutes\_asleep} & 0.23 & [0.14,0.30] \\
\texttt{total\_time\_in\_bed} & 0.23 & [0.14,0.30] \\
\texttt{total\_minutes\_deep} & 0.24 & [0.16,0.30] \\
\texttt{total\_minutes\_light} & 0.22 & [0.13,0.28] \\
\texttt{total\_minutes\_rem} & 0.21 & [0.14,0.26] \\
\texttt{total\_minutes\_wake} & 0.23 & [0.12,0.31] \\
\texttt{min\_spo2} & 0.28 & [0.21,0.34] \\
\texttt{avg\_spo2} & 0.33 & [0.25,0.39] \\
\texttt{max\_spo2} & 0.30 & [0.24,0.36] \\
\texttt{nightlyRelative} & 0.12 & [0.09,0.16] \\
\bottomrule
\end{tabularx}

\begin{flushleft}
\end{flushleft}
\end{table}

\newpage
\subsection*{Smartphone Data Completeness}
Completeness was assessed within each participant's predefined study window. 
App-state records were available for all participants.
For continuous sensing modalities, data availability and observed sensing coverage were assessed using three metrics:
\begin{itemize}
    \item \textbf{Participant-level availability:} proportion of participants with at least one valid observation within the predefined study window.
    
    \item \textbf{Participant-day coverage:} proportion of scheduled participant-days with at least one valid observation recorded.
    
    \item \textbf{Observed sensing duration:} duration of recorded sensing observations per day, summarized as median (IQR).
\end{itemize}

Table~\ref{tab:smartphone_completeness} summarizes the resulting metrics. Due to technical issues, in-window data were unavailable for accelerometer, battery, and network data for P0002, P0005, and P0006, and for gyroscope data for P0002, P0006, P0070, P0078, and P0081.
\textcolor{black}{The median daily sensing duration should be interpreted in the context of the foreground-only acquisition protocol, rather than as a measure of data completeness relative to continuous 24-h monitoring.}

\begin{table}[h]
\caption{Technical completeness of smartphone sensing data.}
\label{tab:smartphone_completeness}
\centering
\renewcommand{\arraystretch}{1.05}
\setlength{\tabcolsep}{3pt}
\normalsize
\begin{tabularx}{\textwidth}{Xccc}
\toprule
\textbf{Modality} &
\makecell{\textbf{Participants}\\\textbf{with data, $n/N$}} &
\makecell{\textbf{Participant-days}\\\textbf{with data, $\%$}} &
\makecell{\textbf{Observed sensing duration}\\
\textbf{(min/day), $median (IQR)$}} \\
\midrule
Accelerometer & 97/100 & 79.75 & 5.31 (1.50--132.75) \\
Gyroscope     & 94/100 & 77.24 & 5.98 (1.54--147.18) \\
Battery       & 97/100 & 79.75 & 5.30 (1.50--136.49) \\
Network       & 97/100 & 79.75 & 5.31 (1.50--124.12) \\
\bottomrule
\end{tabularx}

\vspace{2pt}
\begin{minipage}{0.97\textwidth}
\footnotesize
\textit{Note:} Participant-days denote scheduled days with $\geq 1$ observation within the predefined study window. Observed duration represents recorded sensing time and does not imply continuous daily coverage. 
\end{minipage}
\end{table}

\newpage
\subsection*{Validation of Active Assessment Data}
\begin{figure}[h]
    \centering
    \includegraphics[width=0.95\linewidth]{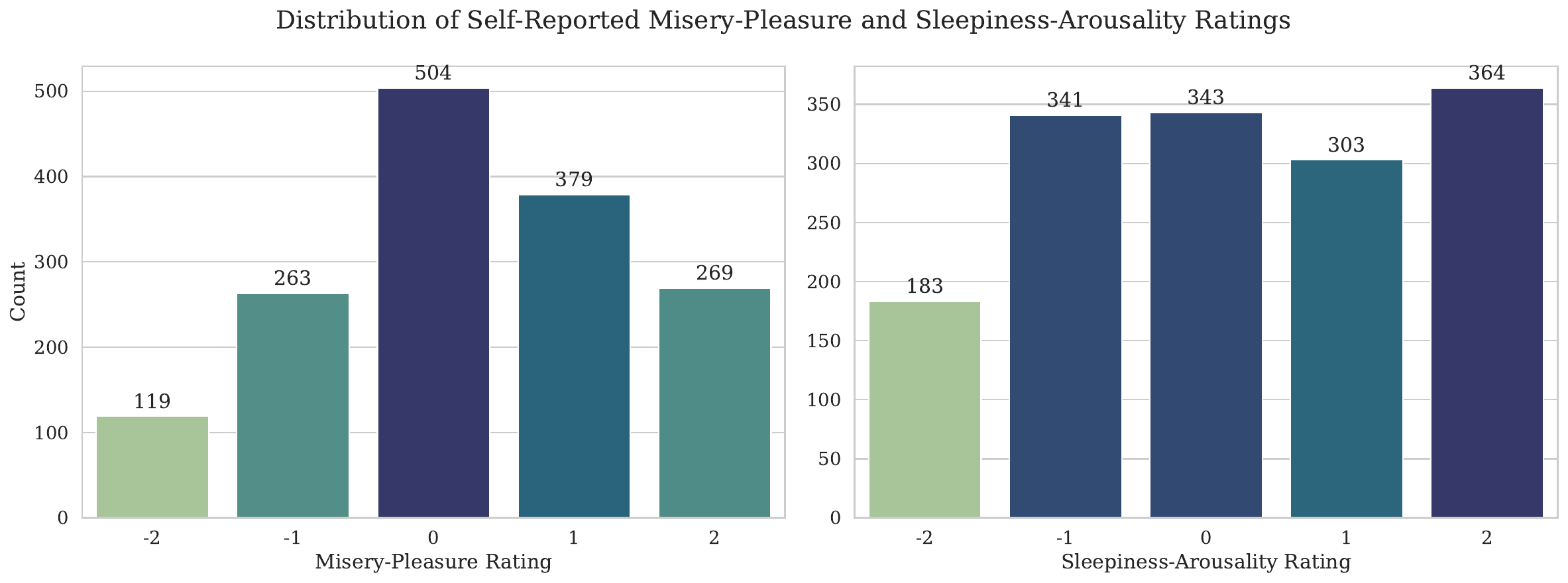}
    \caption{
    Distribution of in situ daily mood self-reports across the bipolar Likert scale: misery–pleasure (left) and sleepiness–arousal (right). X-axis, Likert values ($-2$ to $+2$); y-axis, count.
    }
    \label{fig:techval_mood}
\end{figure}

\begin{figure}[b]
    \centering
    \includegraphics[width=0.95\linewidth]{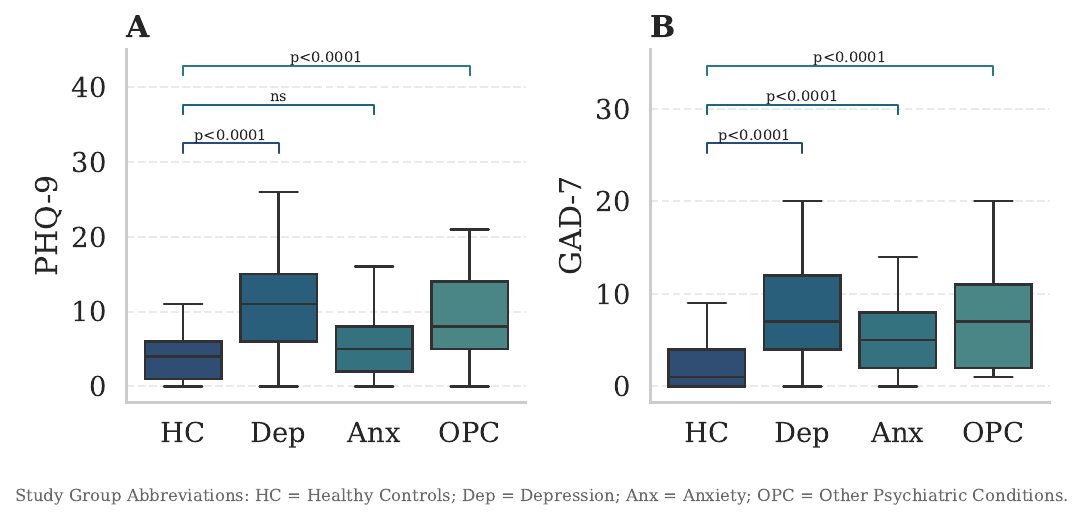}
    \caption{
    Distribution of PHQ-9 (left) and GAD-7 (right) scores across study groups. Group differences were assessed using the Kruskal–Wallis test with Bonferroni-corrected Dunn post hoc comparisons. X-axis, PHQ-9 (0–27) and GAD-7 (0–21) scores; y-axis, study groups.
    }
    \label{fig:techval_phq9_gad7}
\end{figure}

\begin{figure}[h]
    \centering
    \includegraphics[width=0.95\linewidth]{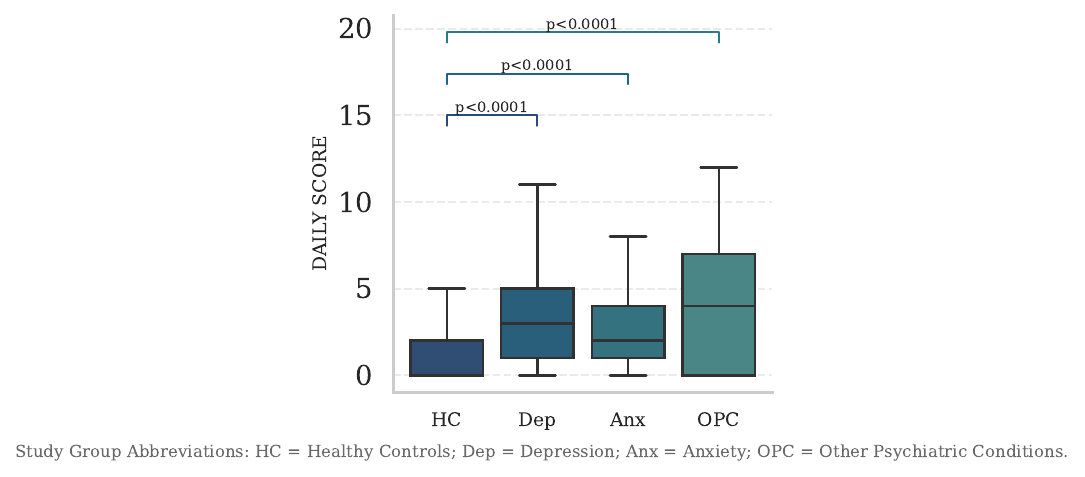}
    \caption{
    Distribution of daily survey scores across study groups. Group differences were assessed using the Kruskal–Wallis test with Bonferroni-corrected Dunn post hoc comparisons. X-axis, daily score (0–12); y-axis, study groups.
    }
    \label{fig:techval_daily_score}
\end{figure}

\textbf{Mood Logs. }
A total of 1,531 paired mood assessments with valid responses for both Misery–Pleasure and Sleepiness–Arousal ratings were available. The response distributions are shown in Fig.~\ref{fig:techval_mood}.
\\
\textbf{Weekly Self-reports. }
A total of 359 PHQ-9 and 347 GAD-7 responses were collected during the study period. 
\textcolor{black}{The \texttt{gad7.csv} file is absent for participant \texttt{P0031}}.
Lower GAD-7 and PHQ-9 scores were observed in the \textit{HC} group (2.47 ± 2.79 and 4.45 ± 3.03) compared with the \textit{Dep} (9.36 ± 4.54 and 12.58 ± 4.87) and \textit{Anx} groups (8.17 ± 4.58 and 8.44 ± 4.45) (Fig.~\ref{fig:techval_phq9_gad7}).
\textcolor{black}{
The PHQ-9 and GAD-7 scores provide complementary information on self-reported depressive and anxiety
symptoms and should be interpreted alongside, rather than as substitutes for clinical diagnoses.
}
\\ 
\textbf{Daily Self-reports. }
We collected 1,344 daily self-report entries, with daily scores calculated as the sum of the four responses. \textit{HC} participants showed lower scores (1.61 ± 1.26) than \textit{Anx} (4.33 ± 2.43) and \textit{Dep} groups (4.56 ± 2.53) (Fig.~\ref{fig:techval_daily_score}).

\begin{figure}[h]
    \centering
    \includegraphics[width=0.95\linewidth]{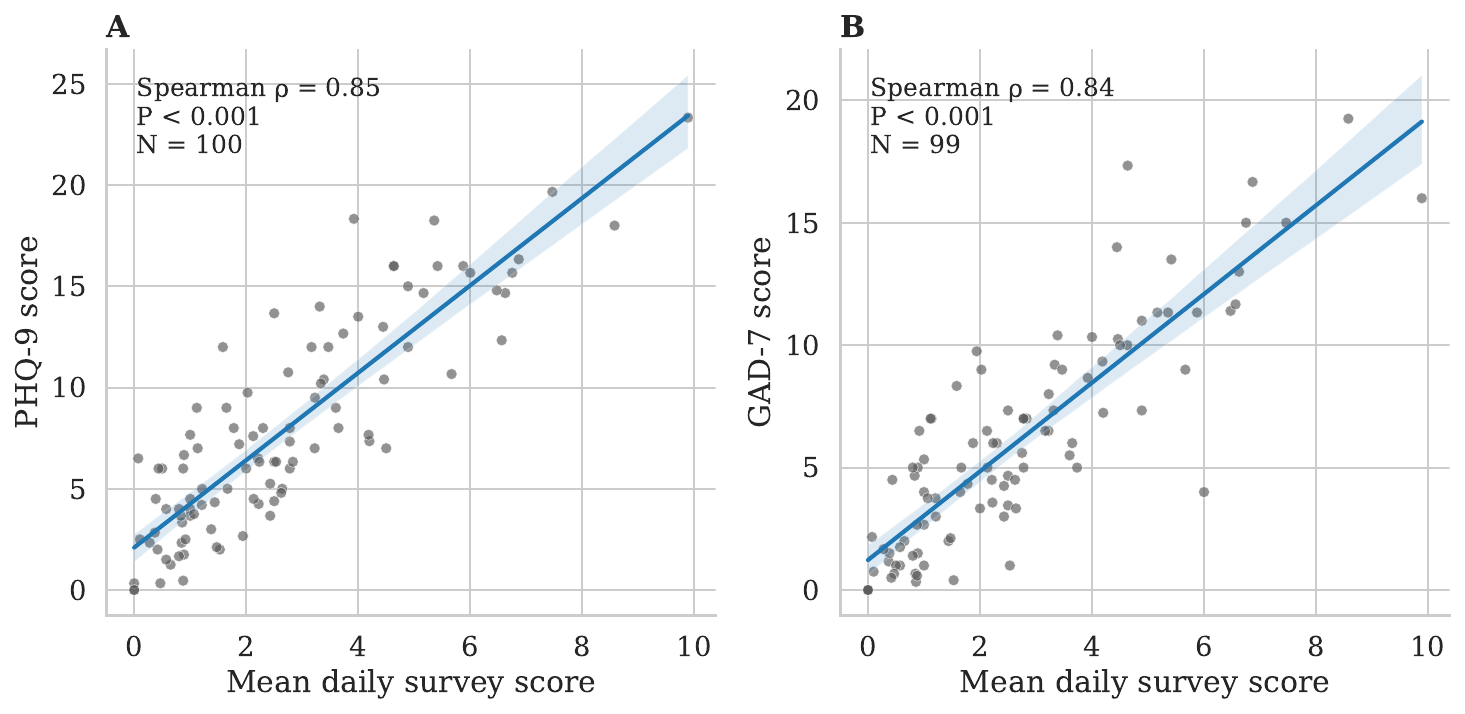}
    \caption{
    Correlation between participant-level mean daily self-report scores and PHQ-9 (left) and GAD-7 (right) scores using Spearman correlation.
    }
    \label{fig:technical_validation_correlation}
\end{figure}

Daily self-report scores and repeated PHQ-9/GAD-7 assessments were aggregated at the participant level before correlation analysis. Participant-level mean daily self-report scores were positively associated with mean PHQ-9 ($\rho$ = 0.85, $P < 0.001$) and mean GAD-7 ($\rho$ = 0.84, $P < 0.001$) scores (Fig.~\ref{fig:technical_validation_correlation}).

\section*{Usage Notes}\label{sec5}
\textbf{Data Access Procedure.}
Due to the sensitive nature of the human participant data, the Neurai-VN dataset\cite{cuong_q_pham_2026_24961549} is distributed under controlled access. 
Prospective users must submit an access request through Zenodo, providing their full name, institutional email address (academic or company), and a brief description of their intended use of the dataset. 
Users must also complete and sign the Data Use Agreement (DUA), which is accessible via the Zenodo record.
Access to the dataset is granted through Zenodo following verification of the submitted DUA and fulfillment of the access requirements. Use of this dataset is subject to compliance with the terms of the DUA.
\\ \\
\textbf{Potential Applications.}
\begin{figure*}[t]
    \centering
    \includegraphics[width=1\linewidth]{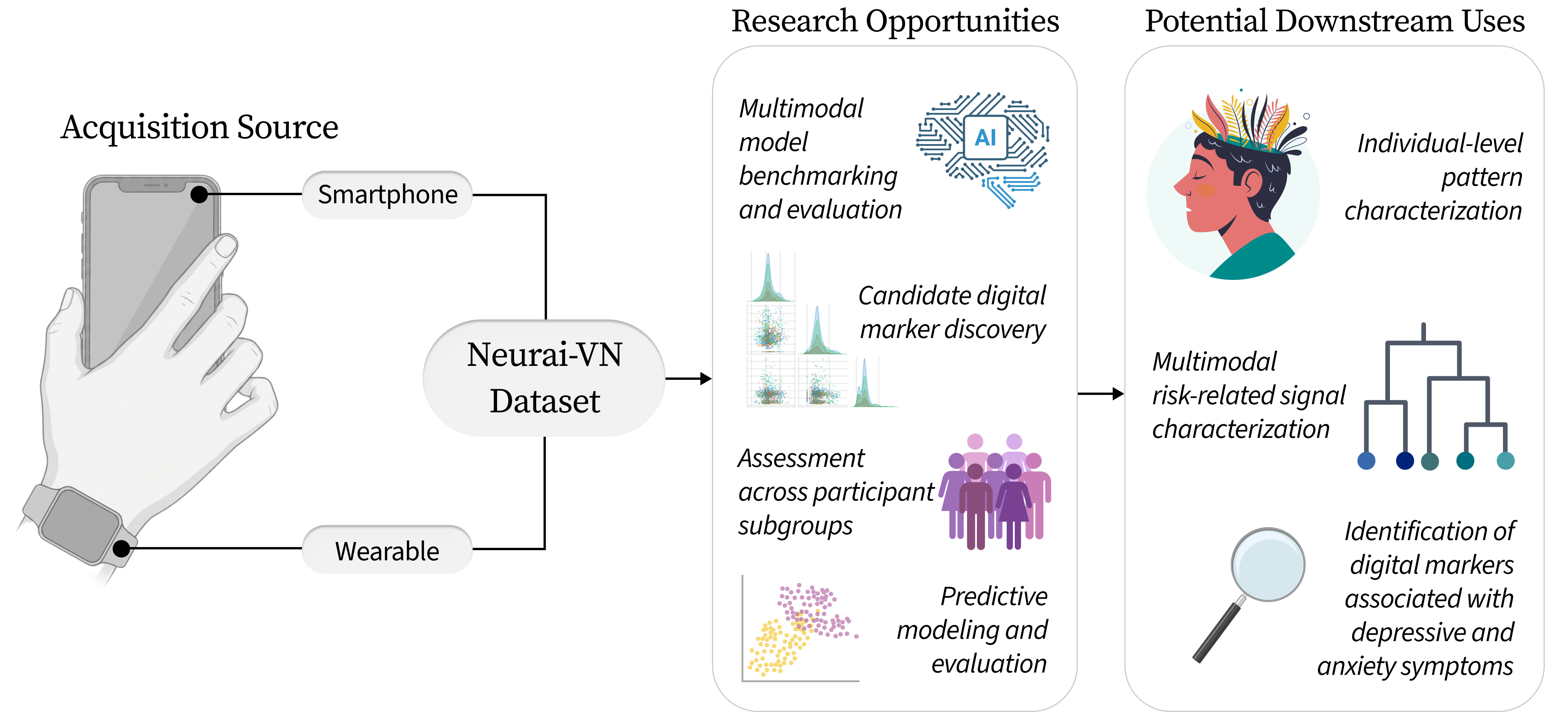}
   \caption{Potential applications of the Neurai-VN dataset. The figure illustrates a conceptual progression from the multimodal dataset to research opportunities and potential downstream uses.}

    \label{fig:potential_application}
\end{figure*}
The Neurai-VN dataset\cite{cuong_q_pham_2026_24961549} provides a multimodal resource for digital phenotyping based mental health study, linking psychiatrist-assigned diagnoses with repeated self-reports, physiological and behavioral patterns collected through smartphone and wearable sensing under free-living conditions.

The dataset can be reused to benchmark and evaluate multimodal AI models.
A separate study has demonstrated this potential by \textcolor{black}{evaluating conventional machine learning models across four binary classification tasks using 15 predefined feature-group configurations through subject-wise cross-validation \cite{pham2026neurai}.
The accompanying code and baseline results provide a reference for future methodological comparisons of machine learning models. 
}

Beyond benchmarking, the dataset also supports the investigation of candidate
digital markers of depression and anxiety, the evaluation of model performance across clinical and demographic subgroups, and the development and evaluation of predictive modelling approaches (Fig.~\ref{fig:potential_application}).
These analyses may help characterize individual-level behavioural and physiological patterns associated with depressive and anxiety symptoms of adults under realistic environment setting. Additionally, information on medication use and prior psychiatric
consultations may also support the assessment of potential confounding factors in downstream analyses.
\\ \\
\textbf{Limitations. }
\textcolor{black}{Several limitations should be considered when reusing this dataset.}
\begin{itemize}
    \item \textcolor{black}{First, the relatively small sample size, particularly within study groups, limits the statistical precision of group-level analyses.
    The uneven sex distribution further constrains the assessment of potential sex-related differences.}

    \item \textcolor{black}{
    Second, voluntary recruitment through social media and affiliated clinical partners may have introduced self-selection bias.
    Mental health stigma, gaps in mental health literacy, and reluctance to disclose symptoms or seek professional care have been documented in Vietnam \cite{tran2025knowledge}.
    These factors may have influenced participation, potentially limiting the representativeness of the cohort.
    Since stigma, mental health literacy, and reasons for non-participation were not directly assessed, their influence on sample composition remains unknown.
    }

    \item Data completeness and temporal coverage vary across participants and modalities, potentially reflecting differences in participant adherence, device characteristics, and acquisition protocols.
    Participants with longer monitoring periods may contribute
    more observations to pooled analyses.
    Researchers should account for differences in monitoring
    duration when analyzing repeated measurements.

    \item \textcolor{black}{
    The diagnostic labels represent primary clinical diagnoses and do not imply the absence of co-occurring psychiatric conditions. 
    Downstream analyses should distinguish
    clinician-assigned diagnoses from self-reported symptom scores and account for assessment timing and recall periods when aligning symptom scores with passive sensing data.
    }    
    
    \item The wearable data were collected using the Fitbit Web API, which is scheduled for deprecation in September 2026 following migration to Google Health APIs (\url{https://developers.google.com/health}). Changes in data access mechanisms and query scopes may affect reproducibility of the original acquisition workflow.

\end{itemize}

\newpage
\section*{Data Availability Statement}
\label{sec:data_availability}
\textcolor{black}{
The Neurai-VN dataset \cite{cuong_q_pham_2026_24961549} is available through Zenodo at \url{https://doi.org/10.5281/zenodo.24961549} under controlled access due to the sensitive nature of the human participant data. Access requires submission of an access request through Zenodo and signing of the Data Use Agreement (DUA), which is accessible via the Zenodo record. The access procedure and conditions of use are detailed in the Usage Notes section.
}

\section*{Code Availability}
\label{sec:code_availability}
The repository at \url{https://github.com/neurai-vn/Neurai-VN-data-descriptor}
documents the structure and data generation workflow of the Neurai-VN dataset\cite{cuong_q_pham_2026_24961549}. The code is implemented in Python 3.10.
The \textit{Neurai} mobile application and administrative dashboard are in-house software developed for multimodal data collection and quality monitoring, respectively.
To support reproducibility, code components for data acquisition, processing, and quality control,
together with documentation of Vietnamese-language assessment items and study-specific configurations, are publicly available through the GitHub repository.
The full source code of the mobile application and administrative dashboard is not currently publicly available.

\section*{Funding}
\label{sec:funding}
The work was partly funded by the VinUni-Illinois Smart Health Center (VISHC) Research Funding Program, and the French National Research Agency (ANR) under the France 2030 program [MIAI Cluster ANR-23-IACL-0006]. 
The funders had no role in the study design; data collection, analysis, or interpretation; writing of the manuscript; or the decision to submit the article for publication.

\newpage
\bibliography{sn-bibliography}

\backmatter


\end{document}